\documentclass{article}
\usepackage{microtype,graphicx,booktabs}
\usepackage{capt-of}
\usepackage{hyperref}
\newif\ifarxiv
\arxivtrue
\ifarxiv
  \usepackage[preprint]{icml2027}
  \usepackage{capt-of}
\else
  \usepackage{icml2027}
\fi
\usepackage{amsmath,amsfonts,bm}

\def\eqref#1{equation~\ref{#1}}
\def\1{\bm{1}}

\DeclareMathAlphabet{\mathsfit}{\encodingdefault}{\sfdefault}{m}{sl}
\SetMathAlphabet{\mathsfit}{bold}{\encodingdefault}{\sfdefault}{bx}{n}

\usepackage{url}
\icmltitlerunning{Learning to Trade Efficiently with Financial World Models}
\newcommand{\papertitleblock}{%
  \icmltitle{Learning to Trade Efficiently with Financial World Models}
  \icmlsetsymbol{equal}{*}
  \icmlsetsymbol{advising}{\ensuremath{\dagger}}
  \vspace{-5pt}
  \begin{icmlauthorlist}
    \icmlauthor{Humzah Merchant}{brown,equal}
    \icmlauthor{Bradford Levy}{chicago,equal,advising}
    \icmlauthor{Randall Balestriero}{brown,advising}
  \end{icmlauthorlist}
  \icmlaffiliation{brown}{Brown University}
  \icmlaffiliation{chicago}{University of Chicago}
  \icmlcorrespondingauthor{}{humzah\_merchant@brown.edu}
  \icmlcorrespondingauthor{}{bll@uchicago.edu}
  \icmlcorrespondingauthor{}{randall\_balestriero@brown.edu}
  \vskip 0.15in
}
\newcommand{\papernotice}{\icmlEqualContribution\ \textsuperscript{\ensuremath{\dagger}}Equal advising.}
\newcommand{\paperabstract}{%
\begin{abstract}
Given a fixed compute budget, can learning to predict the world outperform directly learning to act in it? We investigate this question in financial markets, where decision-making decomposes into predicting market outcomes and optimizing a portfolio given that knowledge. Despite known downstream objectives and readily available supervision, the signal-to-noise ratio is exceptionally low. We derive an optimal compute allocation between task-agnostic predictive learning and task-specific policy learning under a local gradient-estimation criterion, showing that the separation can be computationally advantageous even without improving the signal-to-noise ratio of the task-specific objective. We introduce LeJEPA-WM, a financial world model that autoregressively predicts pretrained, frozen market representations, and subsequently train a lightweight policy head to maximize portfolio Sharpe ratio net of transaction costs. Across ten years of backtesting with a robust transaction cost model, our approach achieves higher out-of-sample Sharpe ratios than both direct supervision and a return-prediction baseline at a fraction of their training compute at their largest evaluated compute budgets.
\end{abstract}

}
\begin{document}
\ifarxiv
  \onecolumn
  \papertitleblock
  \printAffiliationsAndNotice{\papernotice}
  \paperabstract
  %\vspace{-4em}
  \begin{center}
    \centering
    \vspace{-2em}
    \includegraphics[width=\linewidth,height=0.48\textheight,keepaspectratio]{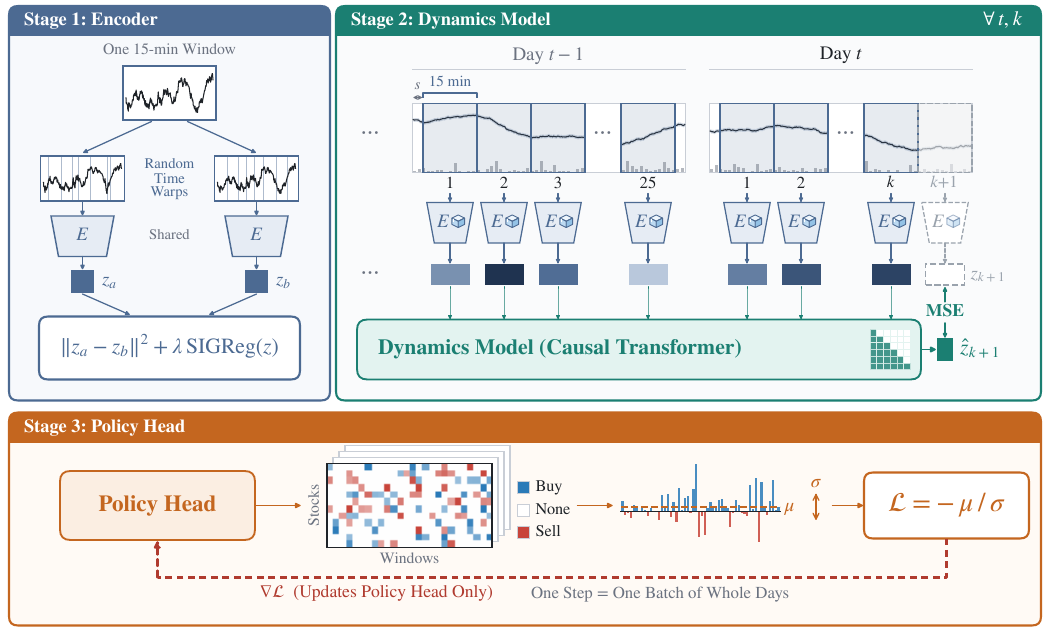}

\captionof{figure}{\textbf{LeJEPA-WM for Finance.}
\textbf{Stage 1:} An encoder $E$ is trained to learn representations of 15-minute stock views, using LeJEPA on pairs of randomly time-warped views. 
\textbf{Stage 2:} With $E$ frozen, each trading day is cut into back-to-back windows. The dynamics model, a causal transformer, reads the representations of the earlier windows of day $t$ and of the days before it. It predicts the next window's representation $\hat z_{k+1}$.
\textbf{Stage 3:} With the dynamics model frozen, a lightweight policy head maps predicted representations to trade actions. It is trained on large batches to maximize the Sharpe ratio $\mu/\sigma$ of 15-minute profits net of transaction costs.}
    \label{fig:arch}

  \end{center}
  \twocolumn
\else
  \twocolumn[\papertitleblock]
  \printAffiliationsAndNotice{\papernotice}
  \paperabstract
\begin{figure*}[t]
    \centering

    \includegraphics[width=1\linewidth]{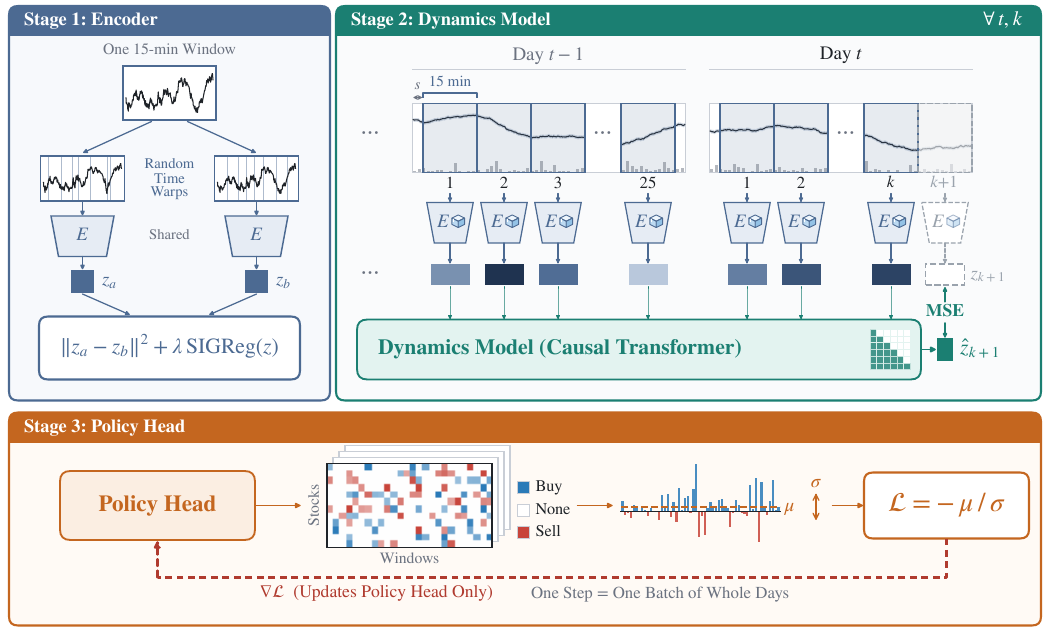}

\caption{\textbf{LeJEPA-WM for Finance.} A financial world model
autoregressively predicts the evolution of market representations
obtained from a pretrained, frozen LeJEPA encoder. A lightweight
policy head maps predicted representations to trades by maximizing
portfolio Sharpe ratio net of transaction costs.}
    \label{fig:arch}

\end{figure*}
\fi

%We focus on 2021--2024 to assess this comparison in more recent markets, using the introduction of the ViT in October 2020 \citep{dosovitskiy2021imageworth16x16words} as a reference point. This restriction does not entirely eliminate technological look-ahead bias, since other components of our methodology were developed later.

\twocolumn[{%
    \centering
    \includegraphics[width=\textwidth]{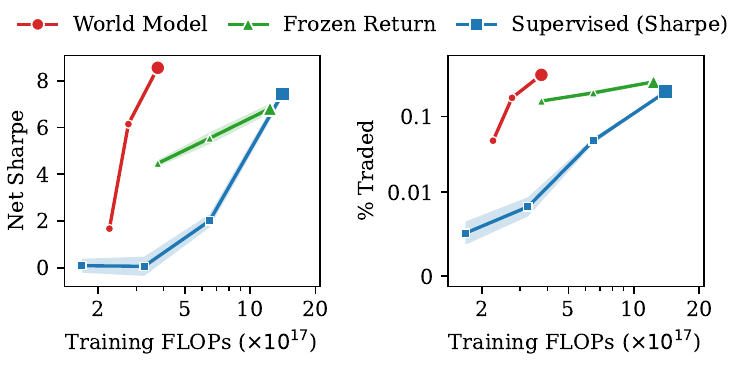}
    \captionof{figure}{The world model outperforms both the frozen return and supervised baselines over the range of compute budgets studied, even when the baselines are afforded substantially more compute. Figure~\ref{fig:perf_vs_year} reports the full time series; its decline over time is discussed in Section~\ref{sec:results} most likely as a result of technological look-ahead bias. Liquid stocks; full stock sample in Figure~\ref{fig:compute_full}.}
    \label{fig:compute}
    \par\vspace{1em}
}]

\section{Introduction}

A central premise of world modeling is that learning how the world works should precede learning how to act in it \citep{https://doi.org/10.5281/zenodo.1207631, lecun-autonomous-machine-intelligence-2022}. The paradigm promises knowledge that is reusable across downstream tasks, learning from passive observations rather than costly interactions, and anticipating the consequences of actions without executing them.

In quantitative finance, however, much of this motivation is absent. The downstream objective is known a priori, supervision is readily available in the form of realized market outcomes, and, under the assumption that our actions do not affect market dynamics, there is no need to learn the consequences of hypothetical actions. Why devote computational resources to learning market dynamics when one could directly optimize the objective of interest? The justification for learning a financial world model thus becomes more demanding: even when the objective is known throughout training, can learning to predict the world outperform directly learning to act in it?

Financial markets are well suited to this question because the decision problem admits a natural decomposition. If future returns and transaction costs were known, the trader would need only to solve a portfolio allocation problem: deciding what to buy or sell and in what quantities to maximize a known objective such as Sharpe. The statistical challenge is acquiring this knowledge. Despite the abundance of financial data, markets operate in an extreme noise regime, where much of the variation in observed outcomes is inherently unpredictable \citep{7104d0bd-69aa-330c-badb-94aa0c8f5bac, 10.1093/rfs/hhm014}. Direct supervision requires learning both predictive structure and the decision rule from these noisy realizations. Under finite compute, the budget must be split between obtaining precise gradient estimates and sufficient gradient updates. \textbf{The objective by which a model is ultimately evaluated need not be the objective under which it most effectively learns.}

Predictive world modeling offers an alternative. Why might learning a more general prediction problem make a specific decision problem easier to solve? Beyond the possibility of abstracting away inherently unpredictable details of the world \citep{lecun-autonomous-machine-intelligence-2022}, it allows much of the knowledge required by a policy to be acquired in a task-agnostic way, independently of the downstream objective. Such an approach need not specify in advance which aspects of market dynamics will prove useful for decision-making; it leaves the identification and exploitation of economically relevant structure to a downstream policy. The informational value of a market observation need not coincide with its economic value: even observations that do not give rise to profitable trades can provide supervision for learning market dynamics. Provided that the predictive representation preserves economically relevant information, this separation allows a large model to be learned under a more informative predictive objective, while confining noisy task-specific supervision to a lightweight decision rule. We formalize this computational motivation by deriving an optimal allocation of compute between predictive and policy learning under a local gradient-estimation criterion, showing that the decomposition can be advantageous even when the gradient signal-to-noise ratio of policy learning is no higher than that of direct supervision.

To investigate this separation empirically, we build on the financial representation learning strategy developed in Towards Financial World Modeling \citep{merchant2026towards} and construct LeJEPA-WM, a financial world model that autoregressively predicts the evolution of frozen market representations. We subsequently train a lightweight policy head to maximize portfolio Sharpe ratio net of transaction costs. Across ten years of backtesting with a robust transaction cost model, we find that this approach outperforms both directly optimizing the trading objective and explicitly predicting future returns, at considerably lower training compute even at their largest evaluated compute budgets, despite sharing the same market data, frozen encoder, predictor architecture, and trading objective. The compute allocation implied by our analysis is broadly consistent with that used in our experiments. Our results suggest that the benefits of learning about the world before learning to act in it may extend beyond settings in which downstream tasks are unknown or interaction with the environment is costly. 

\section{Related Work}
\textbf{World models.} Learning a model of the environment separately from a policy has a long history in model-based reinforcement learning \citep{https://doi.org/10.5281/zenodo.1207631, lecun-autonomous-machine-intelligence-2022}. Dreamer learns policies from imagined latent trajectories \citep{Hafner2020}, while MuZero learns dynamics through quantities directly relevant to planning \citep{schrittwieser2020muzero}. Both use learned dynamics to reason about the consequences of actions. In our setting trades are assumed not to affect market dynamics, so the question is not whether a learned model facilitates planning or reduces the need for interaction, but whether learning predictive structure independently of a known objective facilitates learning the policy itself.

\begin{figure*}[!t]
    \centering
    \begingroup
    \captionof{table}{\textbf{Theoretically implied and realized compute allocation.} Each two-stage route is compared with Supervised (Sharpe). Theoretical rows evaluate the local criterion with end-of-stage gradient statistics, before the fixed setup cost adjustment (range across folds in parentheses); empirical rows report the realized training FLOP ratio and allocation. The frozen return model's low implied compute ratio reflects its end-of-stage gradient SNR, which remains at or above one in five of the eleven folds (Figure~\ref{fig:snr}), suggesting that it is not fully trained.}
    \label{tab:theory-compute}
    \small
    \begin{tabular*}{\textwidth}{@{\extracolsep{\fill}}lccc@{}}
        \toprule
        & \multicolumn{1}{c}{First-stage compute share} & \multicolumn{1}{c}{Compute ratio} & \multicolumn{1}{c}{Head evaluations per} \\
        Compute allocation & (Eq.~\ref{eq:theory-allocation}) & (Eq.~\ref{eq:theory-compute-ratio}) & first-stage evaluation (Eq.~\ref{eq:theory-evaluation-ratio}) \\
        \midrule
        World Model, theoretical (end of stages) & $0.95\;(0.92$--$0.97)$ & $0.29\;(0.19$--$0.63)$ & $47\;(25$--$60)$ \\
        World Model, empirical & $0.98$ & $0.27$ & $20$ \\
        \midrule
        Frozen Return, theoretical (end of stages) & $0.93\;(0.88$--$0.98)$ & $0.16\;(0.03$--$1.15)$ & $55\;(17$--$143)$ \\
        Frozen Return, empirical & $0.99$ & $0.83$ & $5$ \\
        \bottomrule
    \end{tabular*}
    \endgroup

    \vspace{1em}

    \includegraphics[width=\linewidth]{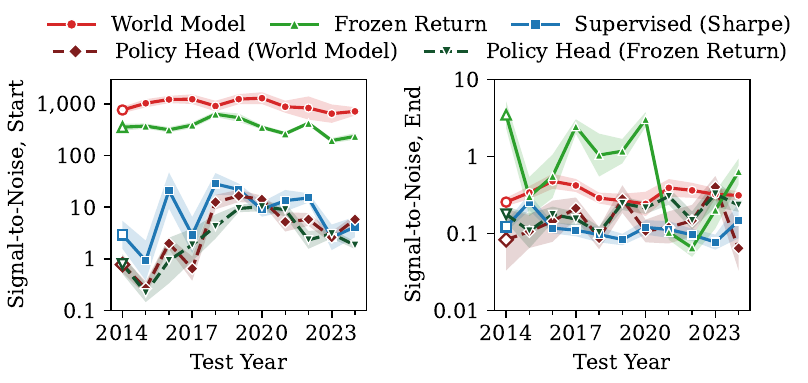}
    \caption{Predictive learning exhibits substantially higher gradient signal-to-noise ratios across folds. The policy head does not consistently exhibit higher gradient SNR than direct supervision. Unlike trading performance (Figure~\ref{fig:perf_vs_year}), gradient SNR exhibits no comparably pronounced temporal decline. Start and end refer to the respective training stages, not synchronized points in the pipeline; both head measurements use the fully trained, frozen predictor.} %add a note that it hints at being undertrained
    \label{fig:snr}
    \vspace{-1em}
\end{figure*}

\textbf{Prediction versus decision optimization.} Decision-focused learning motivates training predictive models under downstream decision objectives rather than in a two-stage predict-then-optimize pipeline, since improvements in predictive accuracy need not translate into better decisions \citep{donti2019taskbasedendtoendmodellearning, elmachtoub2020smartpredictoptimize}. Conversely, separate estimation and optimization can have statistical advantages under correct model specification \citep{elmachtoub2025estimatethenoptimizeversusintegratedestimationoptimizationversus}. We investigate a complementary computational consideration: even when the downstream objective is known, acquiring predictive structure by differentiating through a large model under noisy task-specific supervision may be expensive. Related work connects gradient noise to the trade-off between computation and optimization efficiency \citep{mmccandlish2018empirical}. Rather than studying how to allocate computation across batch sizes for a single objective, we study how to allocate it across two sequential learning objectives.

\textbf{Predictive representation learning.} Joint-embedding predictive architectures learn by predicting representations rather than observations, allowing prediction to abstract away details of the observations \citep{lecun-autonomous-machine-intelligence-2022, assran2023selfsupervisedlearningimagesjointembedding}. Such abstractions need not preserve all information relevant to a downstream task. DINO-WM learns dynamics over pretrained visual representations for planning, while V-JEPA 2 demonstrates the utility of predictive video representations for understanding and planning \citep{zhou2025dinowmworldmodelspretrained, assran2025vjepa2selfsupervisedvideo}. Such world models are task-agnostic: trained without task-specific supervision or reward and applied to new tasks by planning, they are motivated by reuse across tasks and by the scarcity of reward and interaction data \citep{sobal2025learningrewardfreeofflinedata}. We similarly learn dynamics over pretrained representations, using LeJEPA \citep{balestriero2025lejepaprovablescalableselfsupervised}, but in a setting where the task is known and its supervision is abundant, and we train a lightweight policy on the frozen predictor's forecasts rather than use the world model to evaluate hypothetical actions.

\textbf{Financial prediction and direct policy learning.} The difficulty of forecasting asset returns is well documented \citep{7104d0bd-69aa-330c-badb-94aa0c8f5bac, 10.1093/rfs/hhm014}, although nonlinear machine learning has demonstrated improvements in empirical asset pricing \citep{10.1093/rfs/hhaa009}. An alternative to forecasting returns is to optimize risk-adjusted trading performance directly \citep{935097, Zhang_2020}. We build on the task-agnostic representations of high-frequency market observations learned by \citet{merchant2026towards}, but introduce a separate temporal prediction stage. Our comparison isolates the choice between learning the temporal predictor under a latent prediction objective and learning it under task-specific supervision, using a shared encoder, predictor architecture, and trading objective.

\section{Decomposing Learning}
\label{sec:theory}

\textbf{Prediction and decision-making.}
A trader who knew future returns and transaction costs would face only an allocation problem: choosing the positions across stocks and trading windows that maximize a portfolio-level objective such as Sharpe. The fundamental statistical difficulty is acquiring the knowledge on which these decisions depend.

More generally, let $X$ be the available market history, $Y$ the relevant future market outcomes, and $w=\pi(X)$ the portfolio allocation vector under policy $\pi$. Under exogenous market dynamics, $p(Y\mid X,w)=p(Y\mid X)$: trading incurs costs but does not change the distribution of future market outcomes. The optimal policy can be expressed as
\[
    \pi^*\in\arg\max_{\pi\in\mathcal{P}}\mathcal{J}(\pi;p),
\]
where $p$ is the joint law of $(X,Y)$, $\mathcal{J}$ the known economic objective evaluated under $p$, and $\mathcal{P}$ the feasible policy class. For example, in the classical unconstrained, frictionless single-period setting, given the conditional excess-return mean $\mu(X)\neq0$ and positive-definite covariance $\Sigma_r(X)$, a maximum-Sharpe portfolio has direction $\Sigma_r(X)^{-1}\mu(X)$ \citep{markowitz_1952}: these quantities must be estimated from data, but the allocation given them is closed-form. Our net portfolio Sharpe objective is more general, depending on the distribution of net portfolio profits across trading windows, but the distinction remains: learning the relevant distribution and optimizing a known objective under it are separate problems.

\textbf{Sequential learning.}
This motivates a decomposition of the policy $\pi=h_\phi\circ f_\theta$, where $f_\theta$ learns predictive structure and $h_\phi$ maps it to decisions (with any additional observed inputs), with parameter vectors $\theta$ and $\phi$, respectively. Direct supervision learns both components through this task-specific objective. We instead train the predictor under a predictive loss $\mathcal{L}_f$, freeze it, and subsequently train the head under the task-specific loss $\mathcal{L}_h$. Writing $\operatorname{Train}_f$ and $\operatorname{Train}_h$ for the two training procedures, with compute budgets $C_f$ and $C_h$,
\begin{align*}
    \hat\theta(C_f)&=\operatorname{Train}_f(\mathcal{L}_f;C_f),\\
    \hat\phi(C_h;\hat\theta)&=\operatorname{Train}_h(\mathcal{L}_h;\hat\theta,C_h).
\end{align*}
The second learning problem thus depends on the solution of the first. The predictive representation need not specify the full conditional distribution, provided it retains the information needed for the downstream objective. Latent prediction with MSE does not guarantee such sufficiency.

\textbf{Gradient noise under finite compute.}
At a fixed checkpoint, let $G=\nabla_\vartheta\mathcal{L}(\vartheta;B,\xi)$ be the gradient vector of the batch loss, with $\vartheta$ the trainable parameters, $B$ the sampled batch, and $\xi$ any other gradient-evaluation randomness. Conditional on the training data and checkpoint (including any frozen predictor), let $g=\mathbb{E}_{B,\xi}[G]\neq0$ and $\Sigma=\operatorname{Cov}_{B,\xi}(G)$. Define the signal-to-noise ratio as
\begin{equation}
    \mathrm{SNR}=\frac{\|g\|^2}{\operatorname{tr}(\Sigma)}.
    \label{eq:theory-noise-scale}
\end{equation}
This uses whole-batch gradients, including for nonseparable objectives such as portfolio Sharpe. For $N$ independent draws $G_j$ from the same sampler, $\hat g_N=N^{-1}\sum_{j=1}^N G_j$ has relative mean-squared error (Appendix~\ref{app:theory-compute})
\begin{equation}
    V \equiv \frac{\mathbb{E}\|\hat g_N-g\|^2}{\|g\|^2}
    =\frac{1}{N\,\mathrm{SNR}}.
    \label{eq:theory-gradient-error}
\end{equation}
Here $\|\cdot\|$ is the Euclidean norm and $\operatorname{tr}$ the trace. If each evaluation costs $c$ FLOPs, a compute budget $C$ affords approximately $N=C/c$ evaluations. Thus, the relative error is $c/(C\,\mathrm{SNR})$: obtaining a precise gradient estimate is expensive when supervision is noisy or when the model itself is expensive to evaluate.

Batch size introduces an additional consideration. Under fixed compute \(C\), the relative gradient estimation error is \(c(B)/(C\,\mathrm{SNR}(B))\), where both the cost and signal-to-noise ratio of a gradient evaluation depend on the batch size \(B\). Increasing the batch size may improve the precision of individual gradient estimates at the expense of the number of evaluations that can be performed. For nonseparable objectives such as Sharpe, batch size additionally changes the objective being optimized: the expected mini-batch Sharpe need not equal the population Sharpe, nor need their gradients coincide. Figure \ref{fig:batch_bias} illustrates the bias and variability of mini-batch Sharpe estimates, while Figure \ref{fig:batch_size} examines the downstream consequences of varying the batch size during training.

Let $i\in\{f,h,s\}$ index predictive learning, policy-head learning, and direct supervision, with gradients over $\theta$, $\phi$, and $(\theta,\phi)$, respectively. Write $S_i=\mathrm{SNR}_i$ and $c_i$ for the corresponding FLOPs per gradient evaluation, assuming both are positive and finite. Allocate a fraction $0<\alpha<1$ of total compute $C$ to predictive learning and the remainder to policy learning. In general, the local predictor and head statistics depend on the attained checkpoints; in particular, $S_h$ depends on $\hat\theta(\alpha C)$ as well as on the head parameters. We first hold these statistics and per-evaluation costs fixed to obtain a tractable local allocation rule. Appendix~\ref{app:theory-sequential} extends the criterion to compute-dependent statistics; Appendix~\ref{app:theory-compute} accounts for fixed setup costs, including generating frozen predictions.

\textbf{Optimal compute allocation.}
To quantify the computational cost of resolving both learning
signals, we adopt the aggregate relative gradient estimation
error $V_{\mathrm{hier}}(\alpha)=V_f+V_h$ as an allocation
criterion. By Eq.~(\ref{eq:theory-gradient-error}),
\begin{equation}
    V_{\mathrm{hier}}(\alpha)=\frac{1}{C}
    \left(\frac{c_f}{\alpha S_f}
    +\frac{c_h}{(1-\alpha)S_h}\right),
    \label{eq:theory-compute}
\end{equation}
whereas direct supervision has relative gradient estimation error $V_s=c_s/(CS_s)$. The allocation minimizing Eq.~(\ref{eq:theory-compute}) is
\begin{equation}
    \alpha^*=\frac{1}{1+\sqrt{\frac{c_h}{c_f}\frac{S_f}{S_h}}}.
    \label{eq:theory-allocation}
\end{equation}
Substituting this allocation gives the ratio
\begin{equation}
    \frac{V_{\mathrm{hier}}(\alpha^*)}{V_s}
    =\left(\sqrt{\frac{c_f}{c_s}\frac{S_s}{S_f}}
    +\sqrt{\frac{c_h}{c_s}\frac{S_s}{S_h}}\right)^2.
    \label{eq:theory-compute-ratio}
\end{equation}

This is also the ratio of compute budgets required to attain the same value of the respective estimation-error criteria under the fixed-statistics model. Hierarchical learning achieves a lower aggregate relative gradient estimation error at equal compute whenever this ratio is below one. 

\textbf{Advantage without higher policy-head SNR.}
In particular, if $S_h=S_s$, Eq.~(\ref{eq:theory-compute-ratio}) reduces to
\[
    \frac{V_{\mathrm{hier}}(\alpha^*)}{V_s}
    =\left(\sqrt{\frac{c_f}{c_s}\frac{S_s}{S_f}}
    +\sqrt{\frac{c_h}{c_s}}\right)^2.
\]
Thus, informative predictive supervision ($S_f\gg S_s$) and a cheap decision rule ($c_h\ll c_s$) can jointly yield a computational advantage even when task-specific supervision has the same gradient SNR in both approaches. The advantage can persist even when $S_h<S_s$. Decomposition changes where computation under noisy supervision is performed, not necessarily the noise of that supervision.

At the minimizing allocation, the continuous evaluation counts $N_f^*=\alpha^* C/c_f$ and $N_h^*=(1-\alpha^*)C/c_h$ have ratio
\begin{equation}
    \frac{N_h^*}{N_f^*}
    =\frac{1-\alpha^*}{\alpha^*}\frac{c_f}{c_h}
    =\sqrt{\frac{c_f}{c_h}\frac{S_f}{S_h}}.
    \label{eq:theory-evaluation-ratio}
\end{equation}
Thus, the greater the disparity in SNR between predictive and policy learning, and the cheaper the head relative to the predictor, the more gradient evaluations go to learning to act relative to learning to predict: the optimal allocation can devote most FLOPs to predictive learning while performing many more inexpensive evaluations of the head. Figure~\ref{fig:snr} illustrates this regime: predictive learning exhibits substantially higher gradient SNR, while the head does not consistently improve upon the SNR of direct supervision.

Our analysis is local: the criterion is not a bound on policy error, convergence time, or out-of-sample Sharpe, and it does not capture how improving predictive representations affects decision quality or generalization. Repeated epochs provide additional gradient evaluations of the empirical objective, not additional independent market observations. Whether this separation translates into better policies under finite compute is evaluated empirically; Section~\ref{sec:results} compares the allocation implied by this criterion with the one we used (Table~\ref{tab:theory-compute}).

\section{Method}

Our architecture (Figure~\ref{fig:arch}) is trained in three steps, each frozen before the next: a ViT-style encoder, an autoregressive predictor, and a lightweight policy head. Training FLOPs include all computation beyond the training of the shared encoder (approximately $10^{17}$ FLOPs): each model's own training, the frozen encoder's forward passes over the time-shifted copies that model reads, and the world model's forecasts of the training years. 

\textbf{Representation learning.} We adopt the financial representation learning strategy developed by \cite{merchant2026towards}, pretraining a LeJEPA \citep{balestriero2025lejepaprovablescalableselfsupervised} encoder on 15-minute views of each stock's quotes and trades, using time warping as the only augmentation (requiring aggregation of at least 2 seconds per token, on average.) Each view is normalized independently to prevent trivial solutions based on absolute price levels. We subsequently freeze the encoder because we observe that jointly optimizing it under the prediction objective suppresses information about price changes in favor of more persistent features, such as spread and volatility.

\textbf{Predictive world modeling.} Following recent approaches that learn world models over pretrained, frozen representations \citep{zhou2025dinowmworldmodelspretrained, assran2025vjepa2selfsupervisedvideo}, we train a Causal Transformer \citep{vaswani2023attentionneed} on each stock's sequence of embeddings (the day so far and the two previous trading days) to predict the next embedding. This is trained with a standard MSE loss, computed on the 64 leading whitened principal components of the embedding. The predictor is not action-conditioned, as we assume our trades incur transaction costs (calculated specific to each stock-day) but do not affect market dynamics.

\begin{figure*}[t]
    \centering
    \includegraphics[width=1\linewidth]{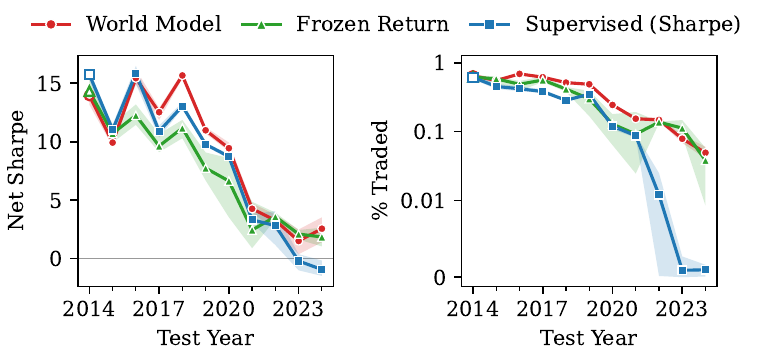}

    \caption{\textbf{Net Sharpe ratio and trading participation across years.} All models exhibit a marked decline, but the world model maintains higher Sharpe ratios and participation throughout. The high absolute Sharpe ratios of the early years most likely reflect technological look-ahead bias and changing market efficiency (Section~\ref{sec:results}). The 2014 point is the validation fold. In-sample results are in Figure~\ref{fig:in_sample} and performance without retraining in Figure~\ref{fig:staleness}. Liquid stocks; full stock sample in Figure~\ref{fig:perf_vs_year_full}.}

    \label{fig:perf_vs_year}
    \vspace{-1em}
\end{figure*}

\textbf{Trading decisions and objective.} A decision $i$ is one stock in one 15-minute window, and its output is a signed trade $w_i \in \mathbb{R}$. No decision is made in the first three 15-minute windows of the day, which the models read only as context, or in the last, leaving 22 decision windows per day. Both the policy head and the supervised baseline are trained to maximize the portfolio Sharpe ratio net of transaction costs, computed over the 15-minute windows of a batch of whole trading days, with trade profits aggregated across stocks within each window. This objective encourages a trade-off between trading participation and selectivity, where excessive selectivity can limit diversification and excessive participation reduces the mean return of trades. To prevent early trading collapse, both are trained with costs ramped linearly from zero to full over the first 10\% of training for the policy heads and 50\% for the supervised model. Training data are time-shifted copies of the training years: each copy moves every day's 15-minute windows later by a random offset of 1 to 899 seconds, drawn once per day and shared across stocks. We detail the trading objective and its optimization in Appendix \ref{app:sup_training}.

\textbf{Trading policy head.} After predictive training, we freeze the predictor and train only a lightweight policy head, a two-hidden-layer MLP. For decision $i$, it accepts the predicted latent $\hat z_i$ together with additional inputs $a_i$: the stock's quoted spread and trailing volatility (which the encoder's per-view normalization removes), the time of day and the cost level. It outputs
\begin{equation}
\begin{aligned}
(u_i, v_i, s_i) &= \mathrm{MLP}_\theta(\hat z_i, a_i), \\
w_i &= \kappa\, e^{s_i}\, \frac{(1+u_i)\,\beta^\top \hat z_i + \sigma_\beta\, v_i}{\tilde\sigma_i},
\end{aligned}
\end{equation}
where $\tilde\sigma_i$ is the stock's trailing volatility relative to its median, $\sigma_\beta$ is the standard deviation of $\beta^\top \hat z$ and $\kappa$ is a fixed scale. $\beta$ is initialized by a ridge regression of the return on $\hat z$ and the last layer of the MLP at zero, so the policy head starts from ``return forecast over volatility''; $\beta$ and the MLP are then trained jointly. Each step uses 128 whole trading days, and the head reads the predictor's forecasts on the same 10 time-shifted copies the predictor was trained on.

\textbf{Frozen return baseline.} To distinguish the benefits of latent prediction from those of separating prediction and decision-making, we additionally train the same causal Transformer to predict future returns using a learning-to-rank softplus loss over all stock pairs in a given day-window, the same setup as the supervised baselines in \cite{merchant2026towards}. As with the world model, we subsequently freeze the Transformer and train a lightweight policy head on its representations under the trading objective. This baseline preserves the sequential learning strategy while replacing latent prediction with an economically motivated prediction objective.

\textbf{Supervised baseline.} The supervised baseline uses the same frozen encoder and the same causal Transformer, trained from random initialization on the trading objective alone. The Transformer's output at each position takes the place of $\hat z_i$ in a trade head of the same form and with the same additional inputs; since there is no forecast to regress on, its linear score starts at random rather than at a ridge solution. Each step uses 16 whole trading days, and the model reads 38 time-shifted copies of the training years, each once.

\section{Experiment}
We use Market-1T \citep{merchant2026towards}, containing 1 Hz top-of-book and candlestick data, restricting our main universe to common stocks listed on NYSE, NYSE American, and Nasdaq priced at \$5 or more. We additionally report results on only trading liquid stocks, which over the previous 20 trading days have a mean daily dollar volume of at least \$10M and a trade in at least 20\% of one-minute bars, and a market value of at least \$1B at the previous close. Every model is trained once on the full sample and the liquid results grade the same positions on the liquid stock-days alone; the main text reports liquid stocks, and each figure's full-sample version is in Appendix~\ref{app:additional_results}. 

For each test year (2015--2024), all models are trained on the five preceding calendar years. Training lengths, learning rates and batch sizes are selected on 2014 using three seeds and kept fixed across subsequent folds. We include the 2014 validation fold in the year-by-year figures for reference, but it is not an independent test year. Each trade is closed at its end after 15 minutes, hedged with the market ETF, and incurs transaction costs equal to a fraction of the quoted spread, \textit{EFQ} \citep{levy2022price}.

\textbf{How each trade's cost is estimated.} For every stock and day, WRDS Intraday Indicators (computed from millisecond TAQ data) give the effective spread, twice the dollar-weighted distance between each trade's price and the quote midpoint, and the time-weighted quoted spread. Their ratio, EFQ, is the share of the quoted spread that the day's trades in that stock actually paid. A trade is charged its stock-day's EFQ times the window's own quoted spread at entry and at exit, so EFQ is used only to charge costs and is never an input to a model. Each trade is entered 10 seconds into the window, which prevents the model from learning trivial quote-bouncing strategies. Figure~\ref{fig:efq} shows EFQ, quoted spreads and the resulting cost over our sample.

We report two numbers for every model. The Sharpe ratio is computed at the same frequency as the training objective: we sum the profit after costs over the stocks in each 15-minute window, take the mean of these window profits over their standard deviation across the year, and annualize by $\sqrt{252 \cdot 22}$, since a trading day has 22 windows with a trade. The \% traded is the share of the test year's decisions that hold a position, after sizes below a minimum position are set to zero (Appendix~\ref{app:additional_results}). A strategy that trades more often has more capacity and more signal. This can be seen in Figure \ref{fig:growth} where the portfolio based on the world model's increased capacity is able to multiply its starting capital the most. 

\subsection{Results}\label{sec:results}

%Figure \ref{fig:compute} shows that the world model outperforms both baselines, even when they are afforded considerably more training compute. Predicting only the returns and subsequently learning a policy is also more compute efficient than directly optimizing the harder trading objective. However, it also suggests that predicting market representations provides a more effective learning objective than predicting returns alone. 

Figure \ref{fig:compute} shows that the world model achieves higher net Sharpe ratios than either baseline attains even with substantially more training compute. Predicting returns before learning a policy also appears more compute efficient than directly optimizing the trading objective, though less so than predicting market representations.

\textbf{Compute allocation.}
Table~\ref{tab:theory-compute} compares the allocation implied by end-of-stage gradient statistics (Appendix~\ref{app:theory-measurement}) and per-evaluation FLOP costs under the criterion of Section~\ref{sec:theory} with the empirical allocation. The implied compute ratio is below one in every fold for the world model and in ten of the eleven folds for the frozen return model. For the world model, both allocations devote the vast majority of compute to predictive learning ($0.95$ versus $0.98$) while performing substantially more policy-head evaluations than predictor evaluations ($47$ versus $20$), and the realized compute ratio of $0.27$ is close to the implied ratio of $0.29$, although the former compares actual training budgets and the latter compares compute requirements under the gradient estimation criterion. For the frozen return model the implied and realized allocations diverge; Appendix~\ref{app:theory-allocation} discusses this, and why our allocation is more conservative with respect to policy learning. %These are retrospective comparisons using statistics from the trained models, not an independent prediction or a demonstration that the empirical allocation is optimal for Sharpe.

\begin{figure*}[t]
    \centering
    \includegraphics[width=1\linewidth]{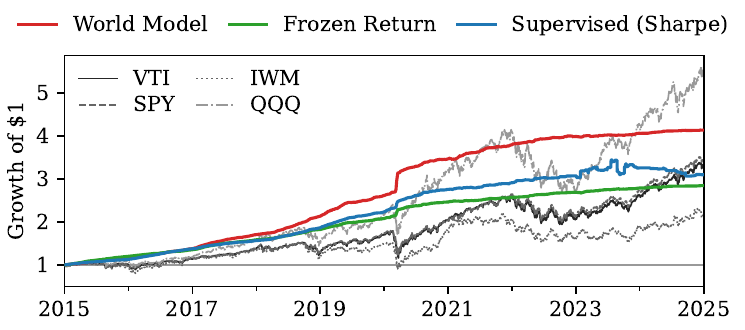}
    \caption{\textbf{Growth of \$1 invested at the start of 2015.} The three methods' portfolios after costs, with four index funds for scale: the total U.S. market (VTI), the S\&P 500 (SPY), the Russell 2000 (IWM) and the Nasdaq-100 (QQQ). The aim is not to end above the S\&P 500 but to earn a return that does not depend on the market, \textbf{especially when the market is going down}. A method's daily return is its profit over the year's largest gross stock exposure in any 15-minute window, so the levels depend on this choice of capital. Liquid stocks; full stock sample in Figure~\ref{fig:growth_full}.}
    \label{fig:growth}
    \vspace{-1em}
\end{figure*}

\textbf{Performance over time.}
All models exhibit a marked decline in net Sharpe and 
trading participation, in and out of sample 
(Figures~\ref{fig:perf_vs_year} and~\ref{fig:in_sample}). 
Gradient SNR exhibits no comparable decline across folds 
(Figure~\ref{fig:snr}). We consider two explanations for this. First, hyperparameters selected 
on 2014 may become less suitable as market dynamics evolve, 
despite annual retraining \citep{lo2004}. The world model's 
widening relative advantage over the other methods in the later 
years of the sample may, however, suggest greater robustness 
to hyperparameter choices or regime shifts.

Second, the decline may reflect technological progress and the associated increase in market efficiency. Technological look-ahead bias arises when algorithms developed after the evaluation period are applied retrospectively, even without access to future observations. As a thought experiment, applying modern machine learning techniques to sufficiently granular market data from the 1920s might yield exceptionally high Sharpe ratios due to their technological advantage over contemporary market participants. As market participants adopt increasingly sophisticated technologies, this relative advantage may erode, with profitable opportunities gradually being competed away \citep{CHORDIA201441, https://doi.org/10.1111/jofi.12365}. Notably, the most pronounced decline occurs in 2021, immediately following the introduction of the Vision Transformer (ViT) in late 2020 \citep{dosovitskiy2021imageworth16x16words}, a core building block of our architecture. Although we cannot disentangle these explanations, the world model retains its relative advantage under the common retrospective evaluation protocol.

\textbf{Latent and return prediction capture different features.}
Despite never being explicitly trained to predict returns, the world model's forecast supports a more profitable policy than the frozen return model's features, likely because it captures information that is not immediately useful purely for return prediction. The two are nevertheless not redundant, as shown in Table~\ref{tab:concat} in Appendix~\ref{app:additional_results}, where concatenating the representations and re-training the policy head leads to better performance than either alone.

\textbf{Is the dynamics model needed?} We train the same policy head directly on the frozen encoder's embeddings, without the dynamics model (Table~\ref{tab:latents_only}, Appendix~\ref{app:additional_results}). On the latest embedding alone it earns almost nothing after costs, and summaries of the history the dynamics model reads help only a little: even with almost four times the data, the best variant remains far below the world model and trades far less often. The encoder alone is therefore not enough; the advantage comes from predicting the next embedding from the sequence.

\textbf{Staleness.} Figure~\ref{fig:staleness} further reveals substantial performance 
decay when individual models are evaluated in subsequent years 
without retraining. Direct supervision tends to
retain positive net Sharpe ratios for longer, potentially reflecting 
the greater selectivity of its learned trading policies. 

\textbf{Batch size.} Varying the number of trading days per optimization step at a fixed total number of training days (Figure~\ref{fig:batch_size}, Appendix~\ref{app:additional_results}) shows the optimum expected from Section~\ref{sec:theory}: for the policy heads, small batches give noisy gradients and large batches leave too few weight updates. The supervised model performs best with the smallest batches tested. Small batches also overstate the Sharpe ratio they estimate (Figure~\ref{fig:batch_bias}).

\textbf{Trading Strategy Analysis.} To read the results as an investor would, we form one portfolio per method from its models' positions over the ten test years (construction in Appendix~\ref{app:portfolio}). Figure~\ref{fig:growth} and Table~\ref{tab:portfolio} report these portfolios on liquid stocks, after costs. All three compound steadily and independently of the market: market betas are within one standard error of zero and the Fama--French factors \citep{fama2015five, carhart1997persistence} explain at most 1.2\% of the daily variance (Table~\ref{tab:factors}). The World Model's volatility comes largely from three gains of 2.5--3.4\% a day in March 2020. For every method, the growth flattens after 2021, as in Figure~\ref{fig:perf_vs_year}.

\section{Limitations and Future Work}

\textbf{Finite compute vs. asymptotic performance.} Both our theoretical analysis and empirical evaluation concern the relative efficiency of learning strategies under finite compute budgets. Whether the world model's computational advantage is accompanied by an asymptotic performance advantage remains an open question. The supervised baseline continues to improve sharply at the largest budget evaluated (Figure~\ref{fig:compute}), and the frozen return model's end-of-stage gradient SNR suggests that it has yet to converge (Figure~\ref{fig:snr}). Either baseline may therefore match or surpass the world model given sufficient compute.

\textbf{Design space and compute optimality.} The space of possible architectures, prediction targets, and training strategies is considerably larger than that explored here. While sharing much of the architecture across methods facilitates a controlled comparison, the optimal design may differ substantially across learning objectives. Our results therefore leave open how much the performance of each method could improve under a more extensive search, and whether their relative computational efficiency would persist.

\textbf{End-to-end world model training.} Jointly training the encoder and dynamics model could improve upon our current approach by learning representations that discard unpredictable noise while preserving the underlying market state. However, because the encoder also defines the prediction target, it can reduce the prediction loss by discarding information that is difficult to predict but potentially useful for trading. In our experiments, joint training favors persistent features, such as spread and volatility, at the expense of information about price changes, consistent with the ``same stock, different views'' results in \cite{merchant2026towards}. An important direction for future work is to develop objectives that distinguish unpredictable noise from economically useful variation.

\section{Conclusion}
Even when the downstream objective is known and supervision is readily available, learning to predict the world can outperform directly learning to act in it at lower training compute. Our analysis identifies a computational motivation for learning predictive structure under informative supervision while restricting noisy task-specific supervision to a lightweight decision rule, even without a policy-head SNR advantage. The relative advantage persists despite declining absolute trading performance. We hypothesize that it also reflects the informational value of observations independently of their economic utility, a generalization mechanism not established by our criterion. Our results suggest that separating the acquisition of knowledge from the acquisition of behavior may be beneficial even when the task is known from the outset.

\section{Acknowledgments}

We acknowledge generous financial support from the Booth School of Business, the Center for Applied AI, and the Chookaszian Accounting Research Center. This research was supported in part by the Pythia computing cluster at The University of Chicago Booth School of Business which is funded by the Office of the Dean. We additionally thank Ralph Koijen and Matteo Gamba for helpful feedback and discussions. 

\clearpage
\bibliography{references}
\bibliographystyle{icml2027}

\clearpage
\onecolumn
\appendix
\section{Theory: Decomposing Learning under Noisy Supervision}
\label{app:theory}

\subsection{Gradient estimation and compute allocation}
\label{app:theory-compute}
Conditional on the training data and checkpoint, let $G_1,\ldots,G_N$ be independent draws of the stochastic batch gradient, with mean $g\neq0$ and covariance $\Sigma$ as defined in Section~\ref{sec:theory}. For $\hat g_N=N^{-1}\sum_{j=1}^N G_j$, independence gives $\mathbb{E}\hat g_N=g$ and $\operatorname{Cov}(\hat g_N)=\Sigma/N$. Taking the trace and dividing by $\|g\|^2$ yields Eq.~(\ref{eq:theory-gradient-error}). This requires independent draws of batches and any other evaluation randomness, not independent trades within a batch.

Write $A=c_f/S_f$ and $D=c_h/S_h$, both positive. For the allocation criterion in Eq.~(\ref{eq:theory-compute}),
\begin{align}
    C V'_{\mathrm{hier}}(\alpha)&=-\frac{A}{\alpha^2}+\frac{D}{(1-\alpha)^2},\\
    C V''_{\mathrm{hier}}(\alpha)&=\frac{2A}{\alpha^3}+\frac{2D}{(1-\alpha)^3}>0.
\end{align}
Setting the first derivative to zero gives $\alpha^*=\sqrt{A}/(\sqrt{A}+\sqrt{D})$, the unique continuous minimizer. Substitution gives $CV_{\mathrm{hier}}(\alpha^*)=(\sqrt{A}+\sqrt{D})^2$. Dividing by $CV_s=c_s/S_s$ yields Eq.~(\ref{eq:theory-compute-ratio}).

\paragraph{Fixed setup costs.}
Suppose a fixed cost $F$ for generating frozen predictions and other hierarchical setup is charged to the predictive stage, with $0\leq F<C$. Then $N_f\simeq(\alpha C-F)/c_f$ and $N_h\simeq(1-\alpha)C/c_h$. The criterion becomes
\begin{equation}
    V_{\mathrm{hier}}(\alpha)=\frac{A}{\alpha C-F}+\frac{D}{(1-\alpha)C},
    \qquad F/C<\alpha<1.
\end{equation}
The minimizing total predictive share is $F/C+(1-F/C)\alpha^*$, where $\alpha^*$ is given by Eq.~(\ref{eq:theory-allocation}). The minimized criterion is $(\sqrt{A}+\sqrt{D})^2/(C-F)$, so the ratio in Eq.~(\ref{eq:theory-compute-ratio}) is multiplied by $C/(C-F)$ if direct supervision has no additional fixed cost. The evaluation ratio in Eq.~(\ref{eq:theory-evaluation-ratio}) is unchanged. All costs must be counted once; setup costs common to both approaches can be excluded from both budgets. The formulas use continuous allocations; with finite budgets, the actual numbers of evaluations must be rounded to feasible positive integers. The criterion assumes fixed gradient statistics and does not prescribe how long either model should be trained as these statistics change.

\subsection{Sequential dependence of gradient statistics}
\label{app:theory-sequential}
The closed-form allocation in the main text treats local gradient statistics as fixed. In the actual training procedure, the attained predictor depends on $C_f=\alpha C$, and the policy head is trained conditional on this frozen predictor with $C_h=(1-\alpha)C$. Its gradient statistics can therefore depend on both budgets. The predictor's own local gradient statistics can also change with $C_f$.

For a fixed total budget $C$ (omitting setup costs for clarity), let $A(\alpha)=c_f(\alpha)/S_f(\alpha)$ and $D(\alpha)=c_h(\alpha)/S_h(\alpha)$ denote the local cost-to-SNR ratios at checkpoints obtained under the corresponding sequential training allocation. For random training checkpoints, these ratios may instead be averaged over training randomness, conditional on the allocation, provided the expectations exist. The analogous plug-in criterion is
\begin{equation}
    V_{\mathrm{seq}}(\alpha)=\frac{1}{C}\left(\frac{A(\alpha)}{\alpha}+\frac{D(\alpha)}{1-\alpha}\right).
\end{equation}
Assuming positive differentiable ratios, any interior minimizer must satisfy
\begin{equation}
    C V'_{\mathrm{seq}}(\alpha)=-\frac{A(\alpha)}{\alpha^2}
    +\frac{D(\alpha)}{(1-\alpha)^2}
    +\frac{A'(\alpha)}{\alpha}+\frac{D'(\alpha)}{1-\alpha}=0.
\end{equation}
The last two terms account for the changing gradient statistics or evaluation costs as compute is reallocated. For instance, holding all other statistics and costs fixed, an increase in the head SNR with predictive compute gives $D'(\alpha)<0$, favoring predictive compute locally. This is not guaranteed; a representation can improve decision quality without increasing the head SNR. If both ratios are treated as constants, the unique minimizer reduces to Eq.~(\ref{eq:theory-allocation}). Otherwise, the criterion need not be convex and an optimal allocation cannot generally be obtained from a single pair of checkpoints. We do not estimate these allocation-dependent functions here. Even with such estimates, this criterion concerns the precision of local gradient estimates, not the accumulated effect of sequential optimization or the downstream performance of the attained policy.

\subsection{Estimating gradient SNR}
\label{app:theory-measurement}
The empirical Sharpe loss is nonlinear in batch moments, so its gradient is not generally the average of independent per-trade gradients. Conditional on the training data and checkpoint, draw $K\geq2$ independent diagnostic batches (and any other evaluation randomness) using the actual loss. Let $G^{(k)}$ be the full gradient of draw $k$. With $\bar G=K^{-1}\sum_{k=1}^K G^{(k)}$, unbiased estimates of noise power $\operatorname{tr}(\Sigma)$ and signal power $\|g\|^2$ are
\begin{align}
    \hat V&=\frac{1}{K-1}\sum_{k=1}^K\|G^{(k)}-\bar G\|^2,\\
    \hat S&=\|\bar G\|^2-\frac{\hat V}{K}.
\end{align}
The estimated SNR is $\hat S/\hat V$ when both are positive; the ratio is not itself unbiased. A nonpositive signal estimate does not imply negative population SNR. The mean gradient here is that of the finite-batch objective under the diagnostic sampler, not necessarily the population Sharpe gradient. In applying the compute criterion, the FLOP cost must correspond to the same batch configuration used to estimate SNR. Comparisons are local to the checkpoint, batch sampler and parameter block; raw gradient SNR depends on parameterization and can decline as the mean gradient approaches zero near a stationary point.

\subsection{Implied and realized compute allocation}
\label{app:theory-allocation}
For the frozen return model the implied and realized allocations in Table~\ref{tab:theory-compute} diverge ($0.16$ versus $0.83$; $55$ versus $5$ head evaluations per first-stage evaluation). The low implied ratio reflects the return model's end-of-stage gradient SNR, which remains at or above one in five of the eleven folds while every other stage ends below one in every fold (Figure~\ref{fig:snr}), suggesting that the return model had not converged within its training budget.

Our empirical allocation is more conservative with respect to policy learning. To reduce the cost of generating frozen predictions, we train the policy head on only 10 distinct views of the training data, compared with the 38 seen by the supervised model and the maximum number of 200 that could be available based on the number of training samples seen by the predictor head. These views can be reused across multiple policy-head evaluations.

\section{Policy Head and Supervised Training Loss Decomposition}
\label{app:sup_training}
To understand the learning signal induced by the portfolio-level objective, we express its gradient as a sum of trade-level contributions. With $r_i$ the hedged return of decision $i$ and $h_i^{\mathrm{in}}, h_i^{\mathrm{out}}$ the quoted half-spreads at entry and exit, the profit of a trade and of window $t$ of day $d$ are
\begin{equation}
\pi_i = w_i\, r_i - c\,\bigl(h_i^{\mathrm{in}} + h_i^{\mathrm{out}}\bigr)\,|w_i|, \qquad P_{d,t} = \sum_{i \in (d,t)} \pi_i .
\end{equation}
Therefore, in the supervised and policy heads, the loss on a batch $\mathcal{B}$ of $T \approx \text{Batch Size} \times 22$ windows is
\begin{equation}
\mathcal{L} = -\frac{\hat\mu}{\hat\sigma}, \qquad \hat\mu = \frac{1}{T}\sum_{(d,t) \in \mathcal{B}} P_{d,t}, \qquad \hat\sigma^2 = \frac{1}{T-1}\sum_{(d,t) \in \mathcal{B}} \bigl(P_{d,t} - \hat\mu\bigr)^2 ,
\end{equation}
and the loss on each sample, in the sense that $\nabla_\theta \mathcal{L} = \sum_i \nabla_\theta \ell_i$ with $\omega$ held fixed, is
\begin{equation}
\ell_i = -\,\omega_{d(i),t(i)}\;\pi_i, \qquad \omega_{d,t} = \frac{1}{T\hat\sigma}\left(1 - \frac{T}{T-1}\,\frac{\hat\mu}{\hat\sigma}\cdot\frac{P_{d,t} - \hat\mu}{\hat\sigma}\right).
\end{equation}
Each trade is thus rewarded with its own profit after costs, weighted by a coefficient shared by all trades in its window: the weight shrinks when the window is already above the batch average and turns negative once it is more than $\hat\sigma/\hat\mu$ standard deviations above it.

The two cost ramps (the first 10\% of training for the policy heads, 50\% for the supervised model) are cross-validated independently and cover approximately the same number of training days (about 25{,}000), as each policy-head step holds eight times as many days as a supervised step.

\newpage
\section{Additional Results}\label{app:additional_results}

\textbf{Grading details.} No decision is made in the first three 15-minute windows of the day or in the last, which leaves 22 windows with a trade. Because a model's sizes are never exactly zero, we apply a minimum position: a size whose magnitude is below the root mean square of that model's sizes over its own training years is set to zero before grading, so it neither earns a return nor pays a cost. The threshold is known before the test year, its level was chosen on 2014, and it is applied to every model, year and sample.

\begin{figure*}[h]
    \centering
    \includegraphics[width=1\linewidth]{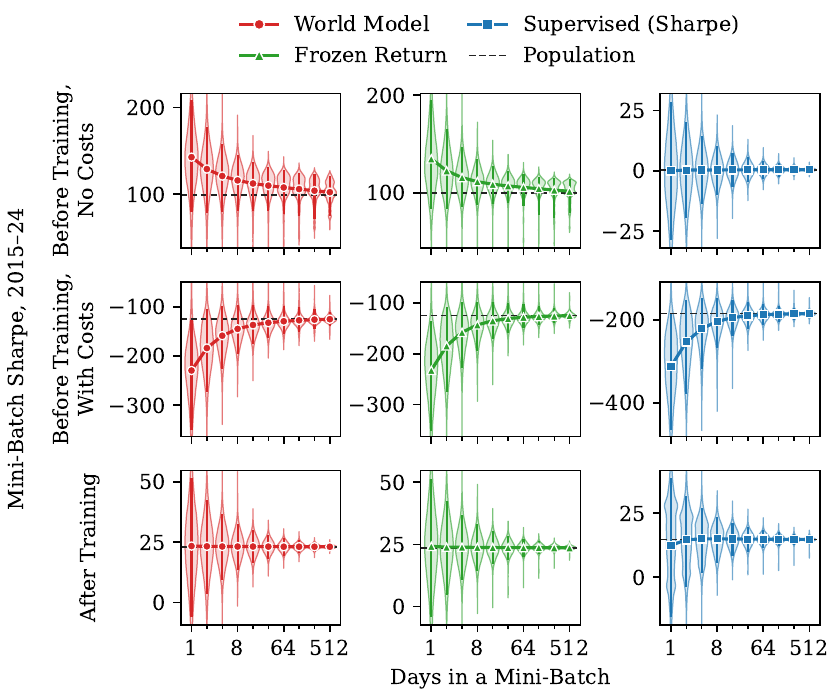}
    \caption{\textbf{Bias and variability of mini-batch Sharpe estimates.} Each panel fixes one model's trades and takes every 15-minute window of its training years as the population; the dashed line is the Sharpe ratio over all of them, the objective a full-batch step would optimize. Violins show the Sharpe ratio of repeatedly sampled mini-batches of whole trading days (markers: mean; bars: 5th to 95th percentile). Rows show the trades at the start of policy training, graded without costs (the objective of the first steps, as costs are ramped in from zero) and with full costs, and the trades after training. A small batch underestimates the standard deviation of profits, because it omits variation across days and rarely contains the extreme windows that dominate it, so its Sharpe ratio is inflated in magnitude, in proportion to the population value: a one-day batch reports roughly 1.4 times the population Sharpe without costs and 1.7 to 1.9 times with costs. Before training the bias is therefore upward without costs, where the policy heads start from a return forecast that is profitable in-sample, downward with costs, and absent for the supervised model without costs, whose random initial trades have zero expected profit. After training the bias largely disappears, while the dispersion of the estimates continues to decrease with batch size. All values are in-sample and annualized from 15-minute windows; the ten folds are pooled after shifting each fold's population Sharpe to the folds' average.}
    \label{fig:batch_bias}
\end{figure*}

\begin{figure*}[h]
    \centering
    \includegraphics[width=1\linewidth]{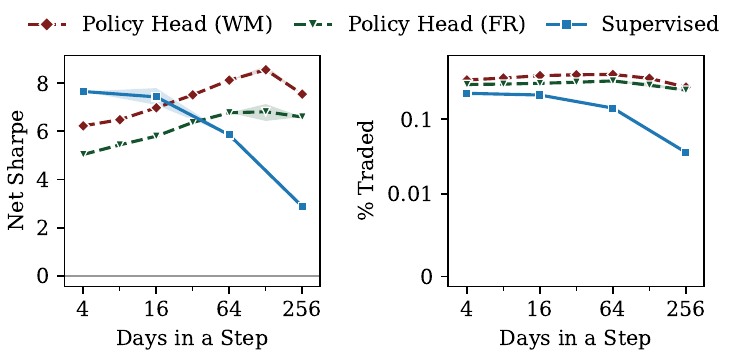}
    \caption{\textbf{Sensitivity to batch size during policy learning.} Each model's total number of training days is held fixed, so more days per optimization step mean fewer steps. The two policy heads have an interior optimum: below it the gradient SNR of a step is low, and above it there are too few weight updates (Section~\ref{sec:theory}). The supervised model has no such optimum within the range tested: it is best at the smallest batch sizes and declines as the batch grows. Liquid stocks; full stock sample in Figure~\ref{fig:batch_size_full}.}
    \label{fig:batch_size}
\end{figure*}

\begin{figure}
    \centering
    % measured cost, liquid stocks, minimum position (every fold graded on later years)
    \includegraphics[width=1\linewidth]{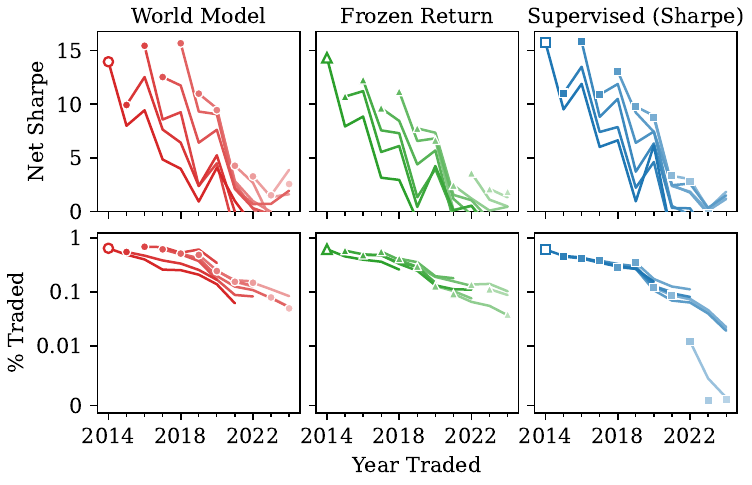}
    \caption{\textbf{Performance decay without retraining.} For each
    fold, we evaluate the trained model in subsequent years, truncating
    each trajectory when net Sharpe becomes nonpositive or the
    evaluation period ends. Liquid stocks.}
    \label{fig:staleness}
\end{figure}

\begin{figure*}[h]
    \centering
    \includegraphics[width=1\linewidth]{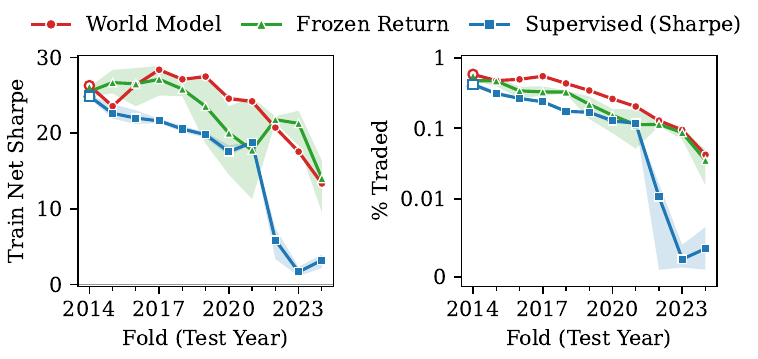}
    \caption{\textbf{In-sample net Sharpe and trading participation.} All three models achieve higher Sharpe ratios in sample, and performance declines across folds in sample as it does out of sample (Figure~\ref{fig:perf_vs_year}). In sample the world model stays above the supervised baseline but close to the Frozen Return model, suggesting better generalization or less overfitting.}
    \label{fig:in_sample}
\end{figure*}

\begin{figure*}[h]
    \centering
    \includegraphics[width=1\linewidth]{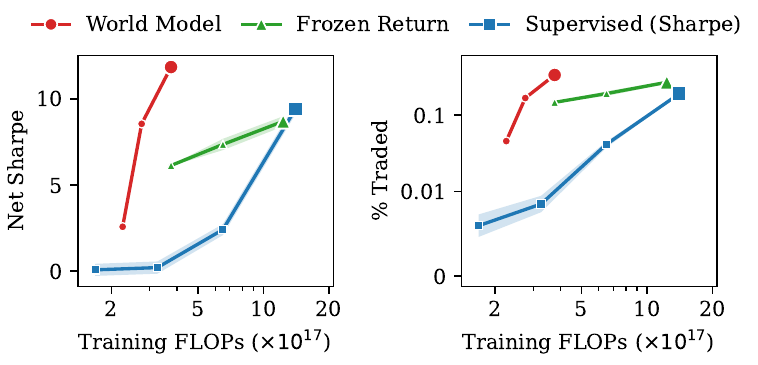}
    \caption{\textbf{Full stock sample: net Sharpe and \% traded against training compute.} Figure~\ref{fig:compute} on every stock in our universe rather than the liquid stocks alone.}
    \label{fig:compute_full}
\end{figure*}

\begin{figure*}[h]
    \centering
    \includegraphics[width=1\linewidth]{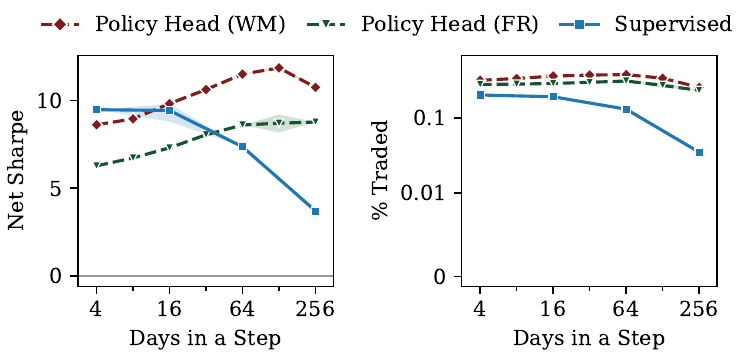}
    \caption{\textbf{Full stock sample: sensitivity to batch size during policy learning.} Figure~\ref{fig:batch_size} on every stock in our universe rather than the liquid stocks alone. Here the frozen return model's policy head is flat from 64 days per step upward (8.60, 8.70 and 8.77 at 64, 128 and 256) rather than peaking at 128.}
    \label{fig:batch_size_full}
\end{figure*}

\begin{figure*}[h]
    \centering
    \includegraphics[width=1\linewidth]{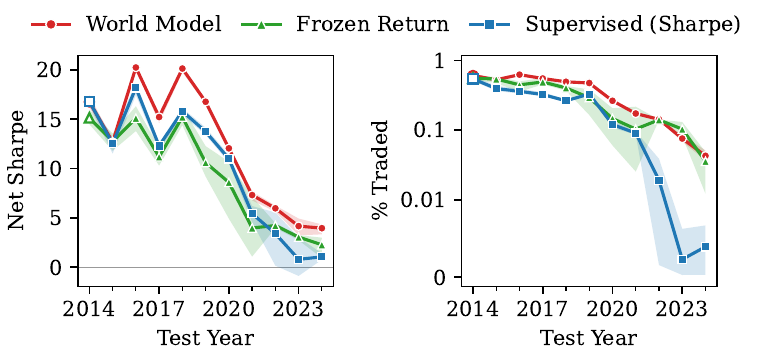}
    \caption{\textbf{Full stock sample: net Sharpe ratio and trading participation across years.} Figure~\ref{fig:perf_vs_year} on every stock in our universe rather than the liquid stocks alone.}
    \label{fig:perf_vs_year_full}
\end{figure*}

\begin{figure}
    \centering
    \includegraphics[width=1\linewidth]{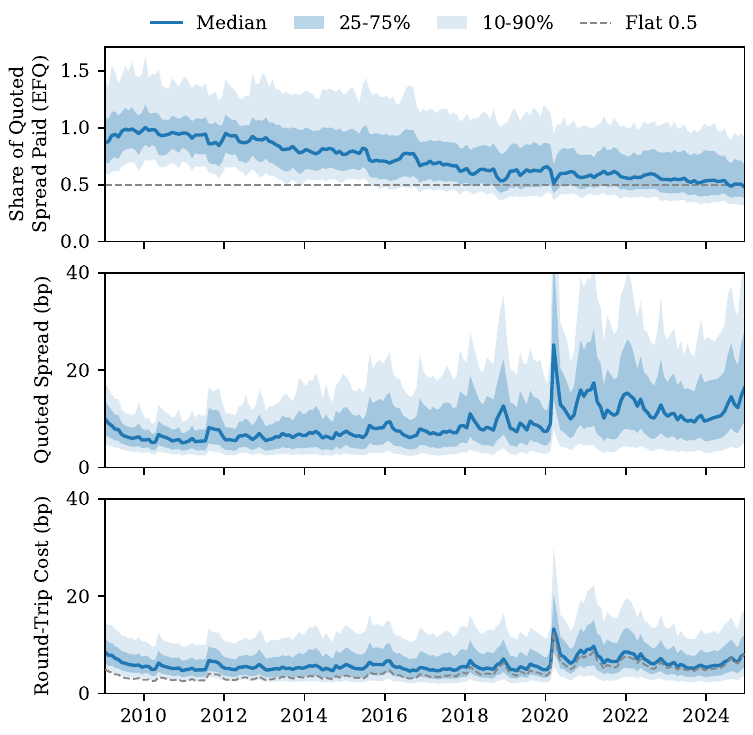}
    \caption{\textbf{Distribution of trading costs for liquid stocks;} full stock sample in Figure~\ref{fig:efq_full}. Though quoted spreads have on average increased, the average round trip price paid has stayed roughly constant over time.}
    \label{fig:efq}
\end{figure}

\begin{figure}
    \centering
    \includegraphics[width=1\linewidth]{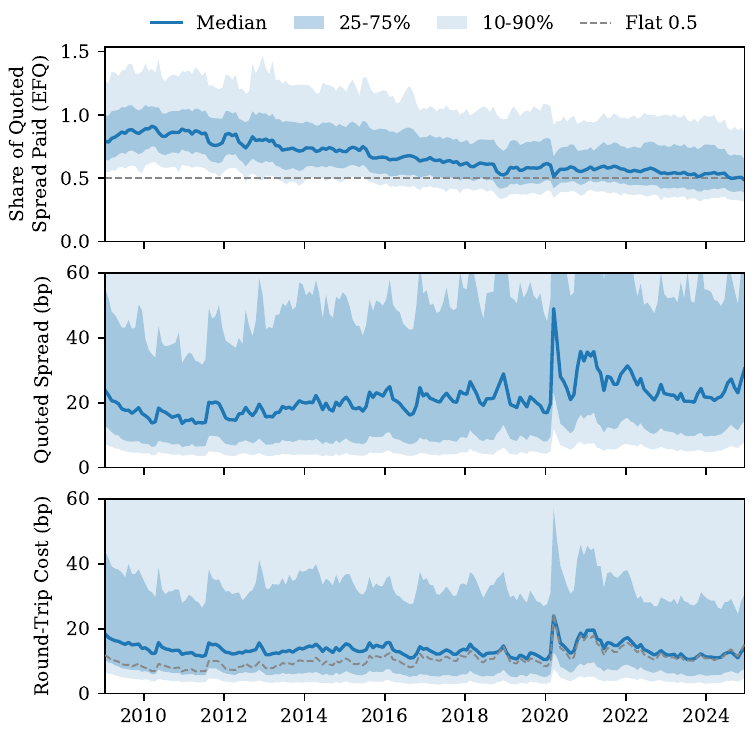}
    \caption{Figure~\ref{fig:efq} on every stock in our universe rather than the liquid stocks alone. The median trading cost is significantly higher and the tail is very large.}
    \label{fig:efq_full}
\end{figure}

\begin{table*}[h]
\centering
\caption{\textbf{Concatenating the two models' features.} Policy head on the World Model's forecast, on the Frozen Return model's features, and on both concatenated. Net Sharpe, with \% traded in parentheses; mean over the ten test years 2015--2024 and three seeds. The policy head on both is ahead of either alone and trades more often, suggesting that the two prediction objectives capture different features.}
\label{tab:concat}
\begin{tabular}{lccc}
\toprule
2015--2024 & World Model & Frozen Return & Both (Concatenated) \\
\midrule
Liquid stocks     & 8.55 (0.35) & 6.81 (0.28) & 9.61 (0.44) \\
Full stock sample & 11.86 (0.34) & 8.71 (0.27) & 12.66 (0.42) \\
\bottomrule
\end{tabular}
\end{table*}

\begin{table*}[h]
\centering
\caption{\textbf{Policy head on the encoder's embeddings, without the dynamics model.} The World Model's policy head, trained as in the main results, reads the frozen encoder's embeddings directly: the latest one alone, or with a fixed summary of the history the dynamics model reads. Variants are trained on 10 time-shifted copies of the training years (as the World Model's head) and on 38 (as the baselines); FLOPs include encoding the copies. Net Sharpe, with \% traded in parentheses, on the liquid stocks and on the full stock sample (the mean of each day's embeddings: of the day so far and of each of the two days before; same time: the embeddings at the same time of day and of the 15 minutes after it); mean over the ten test years 2015--2024, three seeds per year.}
\label{tab:latents_only}
\small
\setlength{\tabcolsep}{4.5pt}
\begin{tabular}{lcccccc}
\toprule
 & \multicolumn{3}{c}{10 copies} & \multicolumn{3}{c}{38 copies} \\
\cmidrule(lr){2-4}\cmidrule(lr){5-7}
Policy head's input & FLOPs & Liquid & Full & FLOPs & Liquid & Full \\
\midrule
Latest embedding alone & $1.1\times10^{17}$ & 0.56 (0.011) & 0.82 (0.009) & $4.2\times10^{17}$ & 1.08 (0.015) & 1.69 (0.013) \\
\quad + mean of all earlier embeddings & $1.1\times10^{17}$ & 2.29 (0.022) & 2.86 (0.020) & $4.2\times10^{17}$ & 3.22 (0.042) & 4.37 (0.037) \\
\quad + mean of each day's embeddings & $1.2\times10^{17}$ & 1.37 (0.013) & 1.88 (0.013) & $4.2\times10^{17}$ & 2.63 (0.033) & 3.40 (0.031) \\
\quad + same time on the two earlier days & $1.2\times10^{17}$ & $-$0.44 (0.005) & $-$0.57 (0.004) & $4.2\times10^{17}$ & 1.06 (0.011) & 1.71 (0.010) \\
Latest four embeddings & $1.2\times10^{17}$ & 0.61 (0.011) & 1.24 (0.010) & $4.2\times10^{17}$ & 1.90 (0.026) & 2.69 (0.023) \\
\midrule
World Model & $3.8\times10^{17}$ & 8.55 (0.353) & 11.86 (0.336) & -- & -- & -- \\
Frozen Return & -- & -- & -- & $1.2\times10^{18}$ & 6.81 (0.285) & 8.71 (0.270) \\
Supervised (Sharpe) & -- & -- & -- & $1.4\times10^{18}$ & 7.43 (0.211) & 9.43 (0.190) \\
\bottomrule
\end{tabular}
\end{table*}

\subsection{Portfolio Analysis}\label{app:portfolio}

This section gives the detail behind the portfolios of Figure~\ref{fig:growth} and Table~\ref{tab:portfolio}. Each method is one portfolio. Within a test year, all of the method's models (three seeds, each with three policy heads for the World Model and Frozen Return) are scaled to the same mean gross exposure and averaged, and the ten test years are joined. Since policy heads are inexpensive to train and evaluate, we average over three heads per seed to reduce variance across training runs. Capital is, per method and year, the largest gross stock exposure held in any 15-minute window; a day's return is the sum of its windows' profits after costs divided by that capital. Because capital is fixed after the fact, the levels of the returns, alphas and betas scale with this choice; Sharpe ratios and $t$-statistics would not change if capital were scaled up or down in every year alike.

Table~\ref{tab:factors} regresses each portfolio's daily return in excess of the T-bill rate on the market, the three and five Fama--French factors, and each with momentum \citep{fama1993common, fama2015five, carhart1997persistence}, with Newey--West standard errors \citep{newey1987simple}. Alpha moves by at most 0.1 percentage points a year across the factor sets and no set explains more than 1.2\% of the daily variance: the portfolios hold each stock for 15 minutes against the market ETF and carry nothing overnight, so they have almost no exposure to daily factor returns.

Table~\ref{tab:return_dist} gives the distribution of returns by stock, window, day, month and quarter, and Table~\ref{tab:names} the ten stocks that added most and least. The World Model's worst month is $-0.46\%$ and Frozen Return has no losing quarter. Their best and worst stocks each move the ten-year result by under one percent of capital (Tesla, for Frozen Return, by 1.9\%), at 1--30 basis points per dollar traded. Supervised (Sharpe) has a similar median stock (2--3 basis points per dollar traded for all three methods) but far wider tails: single stocks add or subtract 5--8\% of capital at hundreds of basis points per dollar traded, and its worst day loses 7.9\%.

\begin{figure*}[h]
    \centering
    \includegraphics[width=1\linewidth]{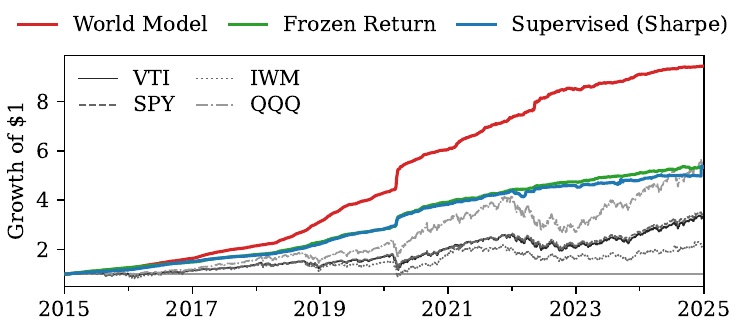}
    \caption{\textbf{Full stock sample: growth of \$1 invested at the start of 2015.} Figure~\ref{fig:growth} on every stock in our universe rather than the liquid stocks alone.}
    \label{fig:growth_full}
\end{figure*}

\clearpage

\begin{table*}[t]
\centering
\caption{\textbf{The three methods as portfolios, 2015--2024.} One portfolio per method, built as described in Appendix~\ref{app:portfolio}; returns are after costs. Sharpe is of the daily returns of the ten years pooled, so it is not the per-year net Sharpe of 15-minute windows reported elsewhere. $\alpha$, $\beta$ and $R^2$ are from a regression of daily excess returns on the five Fama--French factors and momentum, with Newey--West $t$-statistics and standard errors. Liquid stocks; full stock sample in Table~\ref{tab:portfolio_full}.}
\label{tab:portfolio}
\begin{tabular}{lccc}
\toprule
2015--2024 & World Model & Frozen Return & Supervised (Sharpe) \\
\midrule
Return (\% a year) & 14.25 & 10.49 & 11.43 \\
Volatility (\% a year) & 2.40 & 1.53 & 4.50 \\
Sharpe (daily returns) & 5.93 & 6.84 & 2.54 \\
\addlinespace
Six-factor $\alpha$, \% a year ($t$) & 12.59 (9.4) & 8.83 (12.3) & 9.71 (6.1) \\
Market $\beta$ (s.e.) & $-$0.004 (0.009) & $-$0.003 (0.005) & 0.000 (0.005) \\
Six-factor $R^2$ (\%) & 1.2 & 0.6 & 0.2 \\
\addlinespace
Worst day (\%) & $-$0.42 & $-$0.44 & $-$7.86 \\
Worst month (\%) & $-$0.46 & $-$0.67 & $-$7.23 \\
Months with a gain (\%) & 92.5 & 93.3 & 83.3 \\
\addlinespace
Stocks traded & 3{,}014 & 3{,}025 & 2{,}681 \\
Ten best stocks (\% of profit) & 4.2 & 6.0 & 25.8 \\
\bottomrule
\end{tabular}
\end{table*}

\begin{table}[h]
\centering
\caption{\textbf{Full stock sample: the three methods as portfolios, 2015--2024.} Table~\ref{tab:portfolio} on every stock in our universe rather than the liquid stocks alone.}
\label{tab:portfolio_full}
\begin{tabular}{lccc}
\toprule
2015--2024 & World Model & Frozen Return & Supervised (Sharpe) \\
\midrule
Return (\% a year) & 22.53 & 16.80 & 16.89 \\
Volatility (\% a year) & 2.79 & 2.28 & 4.01 \\
Sharpe (daily returns) & 8.07 & 7.38 & 4.22 \\
\addlinespace
Six-factor $\alpha$, \% a year ($t$) & 20.84 (13.7) & 15.17 (13.0) & 15.18 (10.5) \\
Market $\beta$ (s.e.) & $-$0.005 (0.008) & $-$0.007 (0.008) & 0.001 (0.006) \\
Six-factor $R^2$ (\%) & 1.7 & 1.4 & 0.1 \\
\addlinespace
Worst day (\%) & $-$0.50 & $-$0.97 & $-$2.10 \\
Worst month (\%) & $-$0.29 & $-$0.83 & $-$2.39 \\
Months with a gain (\%) & 96.7 & 96.7 & 92.5 \\
\addlinespace
Stocks traded & 5{,}644 & 5{,}831 & 4{,}954 \\
Ten best stocks (\% of profit) & 2.5 & 3.8 & 11.9 \\
\bottomrule
\end{tabular}
\end{table}

\clearpage

\begin{table*}[h]
\centering
\caption{\textbf{Factor regressions of the portfolios' daily returns, 2015--2024, liquid stocks.} Daily returns in excess of the T-bill rate on the market factor, the three and five Fama--French factors, and each with momentum; 2{,}516 trading days. $\alpha$ in percent a year with its $t$-statistic, the market $\beta$ with its standard error (Newey--West, 5 lags), $R^2$ in percent.}
\label{tab:factors}
\resizebox{\textwidth}{!}{%
\begin{tabular}{lccccccccc}
\toprule
 & \multicolumn{3}{c}{World Model} & \multicolumn{3}{c}{Frozen Return} & \multicolumn{3}{c}{Supervised (Sharpe)} \\
\cmidrule(lr){2-4}\cmidrule(lr){5-7}\cmidrule(lr){8-10}
Factors & $\alpha$ ($t$) & Market $\beta$ (s.e.) & $R^2$ & $\alpha$ ($t$) & Market $\beta$ (s.e.) & $R^2$ & $\alpha$ ($t$) & Market $\beta$ (s.e.) & $R^2$ \\
\midrule
Market & 12.66 (9.3) & $-$0.007 (0.010) & 0.3 & 8.86 (12.2) & $-$0.004 (0.005) & 0.2 & 9.76 (6.3) & 0.000 (0.004) & 0.0 \\
Three factors & 12.63 (9.5) & $-$0.006 (0.009) & 0.4 & 8.86 (12.4) & $-$0.004 (0.005) & 0.3 & 9.78 (6.3) & $-$0.001 (0.004) & 0.0 \\
Three factors + momentum & 12.65 (9.4) & $-$0.007 (0.010) & 0.6 & 8.86 (12.3) & $-$0.004 (0.005) & 0.3 & 9.80 (6.3) & $-$0.001 (0.004) & 0.1 \\
Five factors & 12.57 (9.5) & $-$0.003 (0.009) & 0.9 & 8.82 (12.3) & $-$0.003 (0.005) & 0.6 & 9.70 (6.2) & 0.000 (0.005) & 0.1 \\
Five factors + momentum & 12.59 (9.4) & $-$0.004 (0.009) & 1.2 & 8.83 (12.3) & $-$0.003 (0.005) & 0.6 & 9.71 (6.1) & 0.000 (0.005) & 0.2 \\
\bottomrule
\end{tabular}}
\end{table*}

\begin{table*}[h]
\centering
\caption{\textbf{Distribution of the portfolios' returns, 2015--2024, liquid stocks.} By stock: a stock's profit after costs over the ten years, in basis points of capital, and that profit per dollar traded; the indented row drops the least-used stocks, keeping those that carry 99\% of the method's position size. By 15-minute window and by day: in basis points of capital. By month and by quarter: daily returns compounded, in percent. SD is the standard deviation and $N$ the number of stocks or periods.}
\label{tab:return_dist}
\small
\begin{tabular}{lrrrrrrrrrr}
\toprule
 & Min & P10 & P25 & Median & P75 & P90 & Max & Mean & SD & $N$ \\
\midrule
\multicolumn{11}{l}{\textit{World Model}} \\
By stock: contribution (bp) & $-$48.4 & $-$3.5 & $-$0.5 & 1.5 & 8.1 & 17.7 & 78.0 & 4.7 & 10.3 & 3{,}014 \\
By stock: net bp per \$ traded & $-$457.2 & $-$12.8 & $-$2.4 & 2.3 & 8.4 & 21.7 & 525.3 & 3.9 & 32.6 & 3{,}014 \\
\quad stocks carrying 99\% of position size & $-$119.9 & $-$6.2 & $-$1.1 & 2.3 & 6.9 & 15.6 & 190.9 & 3.7 & 13.8 & 2{,}253 \\
By 15-minute window (bp) & $-$39.3 & $-$1.3 & $-$0.4 & 0.0 & 0.6 & 2.0 & 94.8 & 0.3 & 2.1 & 54{,}673 \\
By day (bp) & $-$42.1 & $-$5.2 & $-$0.8 & 3.5 & 10.1 & 18.1 & 335.1 & 5.7 & 15.1 & 2{,}516 \\
By month (\%) & $-$0.46 & 0.09 & 0.35 & 1.07 & 1.65 & 2.27 & 16.96 & 1.20 & 1.68 & 120 \\
By quarter (\%) & $-$0.24 & 0.52 & 1.27 & 3.30 & 4.70 & 6.86 & 20.54 & 3.67 & 3.58 & 40 \\
\addlinespace
\multicolumn{11}{l}{\textit{Frozen Return}} \\
By stock: contribution (bp) & $-$41.5 & $-$3.0 & $-$0.6 & 0.9 & 5.8 & 14.0 & 190.9 & 3.5 & 8.8 & 3{,}025 \\
By stock: net bp per \$ traded & $-$365.9 & $-$13.5 & $-$2.5 & 2.0 & 8.1 & 24.2 & 800.9 & 4.4 & 36.1 & 3{,}025 \\
\quad stocks carrying 99\% of position size & $-$154.4 & $-$6.6 & $-$1.2 & 2.0 & 6.4 & 15.3 & 298.7 & 3.4 & 15.8 & 2{,}210 \\
By 15-minute window (bp) & $-$24.6 & $-$1.1 & $-$0.3 & 0.0 & 0.5 & 1.6 & 51.1 & 0.2 & 1.8 & 54{,}673 \\
By day (bp) & $-$43.7 & $-$5.1 & $-$1.2 & 2.7 & 8.3 & 15.0 & 154.2 & 4.2 & 9.7 & 2{,}516 \\
By month (\%) & $-$0.67 & 0.10 & 0.33 & 0.78 & 1.27 & 1.82 & 7.00 & 0.88 & 0.85 & 120 \\
By quarter (\%) & 0.08 & 0.57 & 0.98 & 2.39 & 3.84 & 4.87 & 10.30 & 2.67 & 2.07 & 40 \\
\addlinespace
\multicolumn{11}{l}{\textit{Supervised (Sharpe)}} \\
By stock: contribution (bp) & $-$788.6 & $-$3.5 & $-$0.5 & 1.2 & 7.2 & 16.6 & 659.6 & 4.3 & 30.5 & 2{,}681 \\
By stock: net bp per \$ traded & $-$737.1 & $-$17.7 & $-$3.0 & 2.6 & 10.1 & 27.4 & 497.8 & 4.1 & 45.8 & 2{,}681 \\
\quad stocks carrying 99\% of position size & $-$737.1 & $-$7.9 & $-$1.0 & 2.7 & 8.6 & 19.4 & 474.4 & 4.1 & 41.1 & 1{,}989 \\
By 15-minute window (bp) & $-$692.8 & $-$0.9 & $-$0.1 & 0.0 & 0.2 & 1.5 & 988.9 & 0.2 & 7.9 & 54{,}673 \\
By day (bp) & $-$786.1 & $-$4.5 & $-$0.4 & 1.6 & 8.8 & 17.0 & 539.2 & 4.5 & 28.3 & 2{,}516 \\
By month (\%) & $-$7.23 & $-$0.25 & 0.40 & 0.90 & 1.58 & 2.09 & 7.11 & 0.96 & 1.44 & 120 \\
By quarter (\%) & $-$4.27 & 0.25 & 1.55 & 2.91 & 5.05 & 5.38 & 11.76 & 2.91 & 2.88 & 40 \\
\bottomrule
\end{tabular}
\end{table*}

\begin{table*}[h]
\centering
\caption{\textbf{The ten stocks that added most and least to each portfolio, 2015--2024, liquid stocks.} \%: the stock's profit after costs over the ten years, in percent of capital. bp: that profit per dollar traded, in basis points. Stocks are listed by ticker.}
\label{tab:names}
\small
\begin{tabular}{llrrlrrlrr}
\toprule
 & \multicolumn{3}{c}{World Model} & \multicolumn{3}{c}{Frozen Return} & \multicolumn{3}{c}{Supervised (Sharpe)} \\
\cmidrule(lr){2-4}\cmidrule(lr){5-7}\cmidrule(lr){8-10}
 & Stock & \% & bp & Stock & \% & bp & Stock & \% & bp \\
\midrule
Best 1 & JELD & 0.78 & 20.8 & TSLA & 1.91 & 2.8 & AMC & 6.60 & 318.7 \\
Best 2 & EAF & 0.67 & 30.1 & NCR & 0.57 & 12.1 & MRTX & 5.45 & 474.4 \\
Best 3 & AIG & 0.64 & 7.4 & JELD & 0.54 & 13.5 & SIRI & 5.35 & 333.0 \\
Best 4 & CLGX & 0.61 & 5.3 & GDDY & 0.50 & 4.3 & FSR & 5.06 & 231.4 \\
Best 5 & NAV & 0.58 & 11.1 & AEL & 0.48 & 8.5 & RVMD & 2.01 & 291.1 \\
Best 6 & NCR & 0.55 & 10.8 & VOYA & 0.48 & 6.1 & JOBY & 1.50 & 169.7 \\
Best 7 & VOYA & 0.54 & 8.3 & FRC & 0.46 & 9.4 & BECN & 0.94 & 63.3 \\
Best 8 & HGV & 0.54 & 6.9 & GKOS & 0.46 & 18.3 & ACHR & 0.89 & 218.5 \\
Best 9 & UNVR & 0.53 & 11.4 & CIT & 0.45 & 8.8 & LAZR & 0.87 & 109.4 \\
Best 10 & CTLT & 0.53 & 4.9 & HGV & 0.44 & 7.0 & DTM & 0.78 & 73.5 \\
\addlinespace
Worst 1 & HSIC & $-$0.48 & $-$5.9 & LCID & $-$0.42 & $-$24.6 & TWNK & $-$7.89 & $-$681.1 \\
Worst 2 & SNA & $-$0.34 & $-$7.3 & AMN & $-$0.27 & $-$21.1 & WAL & $-$2.14 & $-$29.6 \\
Worst 3 & SGEN & $-$0.27 & $-$1.4 & PNM & $-$0.25 & $-$3.7 & SWN & $-$1.99 & $-$246.3 \\
Worst 4 & WRBY & $-$0.27 & $-$28.6 & HSIC & $-$0.25 & $-$4.2 & IMGN & $-$1.87 & $-$416.6 \\
Worst 5 & PCP & $-$0.27 & $-$1.9 & GME & $-$0.23 & $-$8.8 & AYX & $-$1.62 & $-$238.4 \\
Worst 6 & FYBR & $-$0.26 & $-$6.7 & INSM & $-$0.23 & $-$23.6 & ASPN & $-$1.39 & $-$253.0 \\
Worst 7 & AAWW & $-$0.23 & $-$4.2 & AAXN & $-$0.22 & $-$23.2 & IRBT & $-$1.26 & $-$118.0 \\
Worst 8 & ODP & $-$0.23 & $-$17.1 & NVR & $-$0.20 & $-$14.8 & SAM & $-$1.21 & $-$737.1 \\
Worst 9 & FLR & $-$0.21 & $-$4.4 & DNKN & $-$0.20 & $-$2.9 & ETRN & $-$1.14 & $-$35.9 \\
Worst 10 & PNM & $-$0.21 & $-$2.8 & NKTR & $-$0.19 & $-$20.0 & SBNY & $-$1.09 & $-$86.6 \\
\bottomrule
\end{tabular}
\end{table*}

\end{document}